\documentclass[10pt,twocolumn,letterpaper]{article}
\usepackage[pagenumbers]{cvpr}
\usepackage[T1]{fontenc}
\usepackage{array,dblfloatfix,placeins}
\definecolor{cvprblue}{rgb}{0.21,0.49,0.74}
\usepackage[breaklinks,colorlinks,allcolors=cvprblue]{hyperref}
\def\confName{CVPR}
\def\confYear{2027}
\newcommand{\method}{HingeTrace}
\newcommand{\pipeline}{HingeForge}
\newcommand{\R}{\mathbb{R}}
\newcommand{\loss}{\mathcal{L}}
\title{HingeTrace: Learning Transferable 3D Motion Guidance for Articulated Object Manipulation}
\author{%
  Yihang Zhang$^{1,*}$\qquad Shuai Yang$^{2,*}$\qquad Boyun Zhang$^{1,*}$\qquad
  Wenxu Jia$^{1}$\qquad Tao Jin$^{1,\dagger}$\\[.25em]
  {\normalsize $^{1}$Zhejiang University\qquad
  $^{2}$The Hong Kong University of Science and Technology}\\[.12em]
  {\small $^{*}$Equal contribution.\qquad $^{\dagger}$Corresponding author.}
}
\date{}
\begin{document}
\maketitle
\begin{abstract}
Intermediate representations offer a way to transfer the visual-semantic knowledge of pretrained vision-language models (VLMs) to robot manipulation by connecting task understanding with execution. We introduce \method{}, a hierarchical framework for articulated object manipulation that uses 3D part-keypoint trajectories as motion guidance. Focusing on hinged objects, the high-level predictor combines RGB observations, language instructions, initial keypoints, and point-cloud geometry to predict how the target part should move in 3D. These trajectories provide spatial guidance to a downstream execution policy. To extend motion prediction beyond visually simple simulation, we develop \pipeline{}, a Real-to-Sim pipeline that combines real scene photographs with controllable articulated assets, producing visually diverse observations and precise 3D motion labels without robot-action annotations. The predictor is jointly trained on simulation and these real-scene synthetic data. Experiments show that 3D trajectory supervision improves image-plane prediction accuracy over direct 2D prediction, while point-cloud input further improves 3D prediction in photographic scenes. \method{} also outperforms general-purpose VLM baselines in zero-shot tests with new backgrounds and asset appearances. In RLBench closed-loop manipulation, its predicted trajectories improve ACT success from 28.80\% to 43.47\%, demonstrating the value of learned 3D object-motion guidance for robot execution.
\end{abstract}

\section{Introduction}
\label{sec:intro}

\begin{figure}[htbp]
    \centering
    \includegraphics[width=\columnwidth]{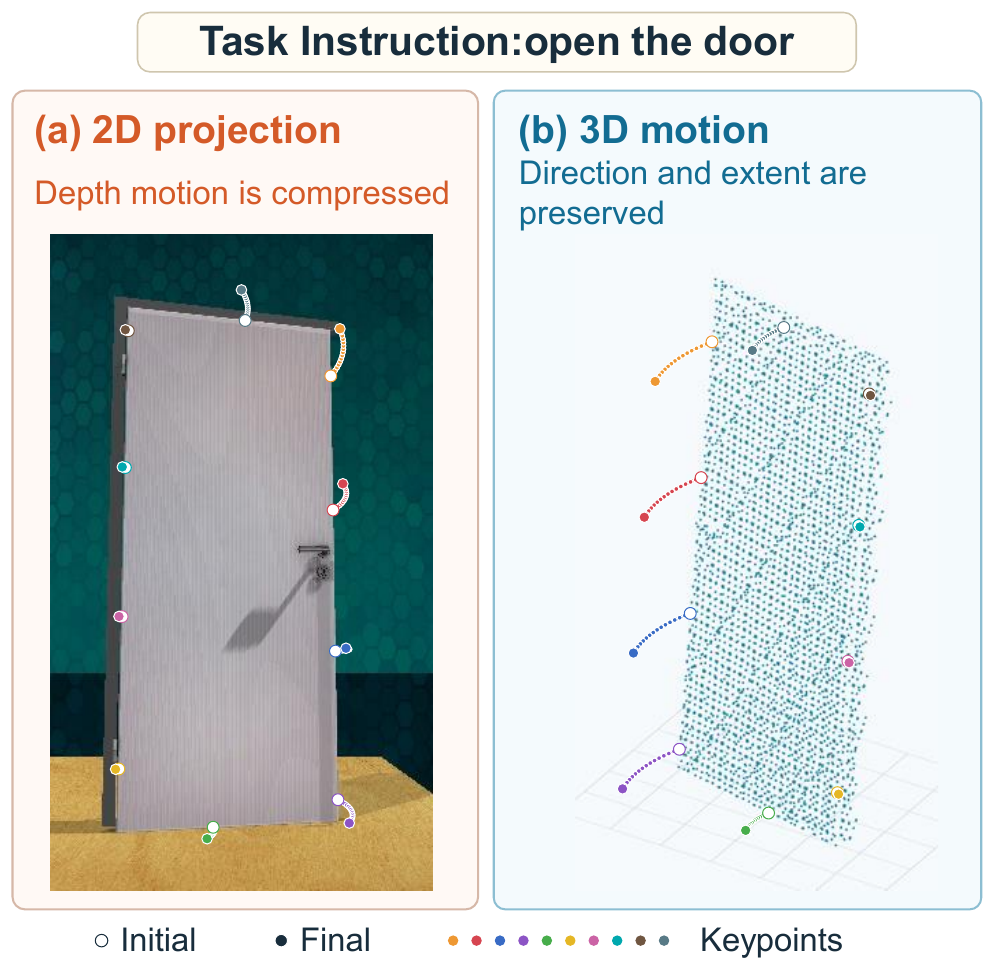}
    \caption{\textbf{Spatial motion can be compressed in an image.} The same ten ground-truth keypoint trajectories are shown in a cropped RGB view and an oblique point-cloud view. Colors identify corresponding points; each curve follows one point over time. The 3D view reveals spatial motion that appears small in the image projection.}
    \label{fig:motion_motivation}
\end{figure}

Developing robot manipulation policies that generalize across objects and environments remains a central challenge. Large-scale robot datasets and generalist policies have expanded the range of behaviors robots can learn~\cite{brohan2022rt,o2024open,team2024octo,kim2024openvla}, yet collecting demonstrations across the diversity of everyday scenes remains costly~\cite{walke2023bridgedata,khazatsky2024droid}. Meanwhile, vision-language pretraining and instruction tuning have produced models with broad visual and semantic knowledge~\cite{radford2021learning,liu2023visual,bai2025qwen3}. Bringing this knowledge into robot manipulation offers a promising way to extend generalization beyond the situations covered by robot demonstrations~\cite{driess2023palm,brohan2023rt}.

A hierarchical policy provides an interface for using this knowledge through an intermediate representation. The high-level model translates its understanding of the scene and instruction into task-relevant guidance, which a low-level policy combines with current observations to generate actions. This guidance can take different forms, including spatial objectives and constraints~\cite{huang2023voxposer,huang2024rekep}. For motion-based guidance, HAMSTER adapts a VLM to predict coarse 2D end-effector paths~\cite{li2025hamster}, and 3D HAMSTER extends this approach to spatial trajectories~\cite{hwang20263d}. Their central insight is that a VLM can contribute to manipulation by predicting an actionable intermediate representation, while a dedicated policy handles execution. This separation also allows high-level motion learning to draw on supervision without robot-action annotations~\cite{li2025hamster}.

We build on this principle for articulated-object manipulation, focusing on hinged parts such as cabinet doors and appliance lids. These tasks require changing the state of a movable part through motion determined by its geometry, hinge arrangement, and initial configuration. A cabinet door swings laterally, whereas a lid rotates upward; even similar-looking doors can move in opposite directions. Prior work uses articulation flow and kinematic representations to guide object manipulation~\cite{eisner2022flowbot3d,yuan2024general,li2026kai}. We describe the desired part motion through trajectories of corresponding keypoints, specifying how it should move to fulfill the instruction.

Articulated motion unfolds in three-dimensional space, making 3D trajectories a natural representation of how a part moves. A 2D trajectory captures only its image-plane projection and omits displacement along the viewing direction~\cite{hwang20263d}. Substantial spatial motion can therefore appear small in the image (Fig.~\ref{fig:motion_motivation}), and distinct movements can produce similar projected paths. We use 3D part-keypoint trajectories to retain the direction and magnitude of motion in space. Learning to predict these trajectories encourages the VLM to connect visual cues, task semantics, and initial part geometry with the spatial evolution of the object. The resulting intermediate representation also gives the execution policy explicit spatial guidance.

To support spatial motion prediction, we further introduce 3D information into the model's input. RGB images provide rich visual-semantic cues, but RGB-only representations can struggle with fine-grained spatial relationships~\cite{chen2024spatialvlm,fan2026any3d}. A target-object point cloud supplies explicit surface geometry to complement these cues. Combining this geometric input with 3D motion prediction, we introduce \method{}, a hierarchical model for hinged-object manipulation. Given an initial image, an instruction, a point cloud, and initial part keypoints, its high-level VLM predicts \emph{3D part-keypoint trajectories as an intermediate representation}. A downstream policy uses this spatial motion guidance together with current observations to generate robot actions.

Training the high-level predictor requires motion data that reflect real scenes. Simulation provides controllable articulated motion and precise 3D labels~\cite{james2020rlbench,xiang2020sapien,gu2023maniskill2}, yet differs visually from real scenes with varied textures, clutter, and layouts. To bridge this gap, we develop \pipeline{}, a Real-to-Sim pipeline that combines real photographs with synthetic articulated motion to generate \emph{real-scene synthetic data} with 3D keypoint trajectory labels, without robot-action annotations. Joint training on these examples and simulated data supports motion prediction in real-scene observations.

Our contributions are threefold:
\begin{itemize}
    \item \method{}, a hierarchical framework for hinged-object manipulation that enriches a VLM with point-cloud geometry and predicts 3D part-keypoint trajectories as spatial motion guidance for a downstream execution policy.
    \item \pipeline{}, a Real-to-Sim pipeline that generates real-scene synthetic motion data with 3D keypoint trajectory labels, addressing the visual gap between simulation and real scenes without requiring robot-action annotations.
    \item An empirical evaluation spanning trajectory prediction, zero-shot generalization, and closed-loop manipulation. The experiments establish the benefits of 3D motion supervision and point-cloud input for prediction, and demonstrate the value of spatial trajectory guidance for execution at novel object poses under viewpoint variation.
\end{itemize}

\begin{figure*}[!tb]
    \centering
    \includegraphics[width=\textwidth]{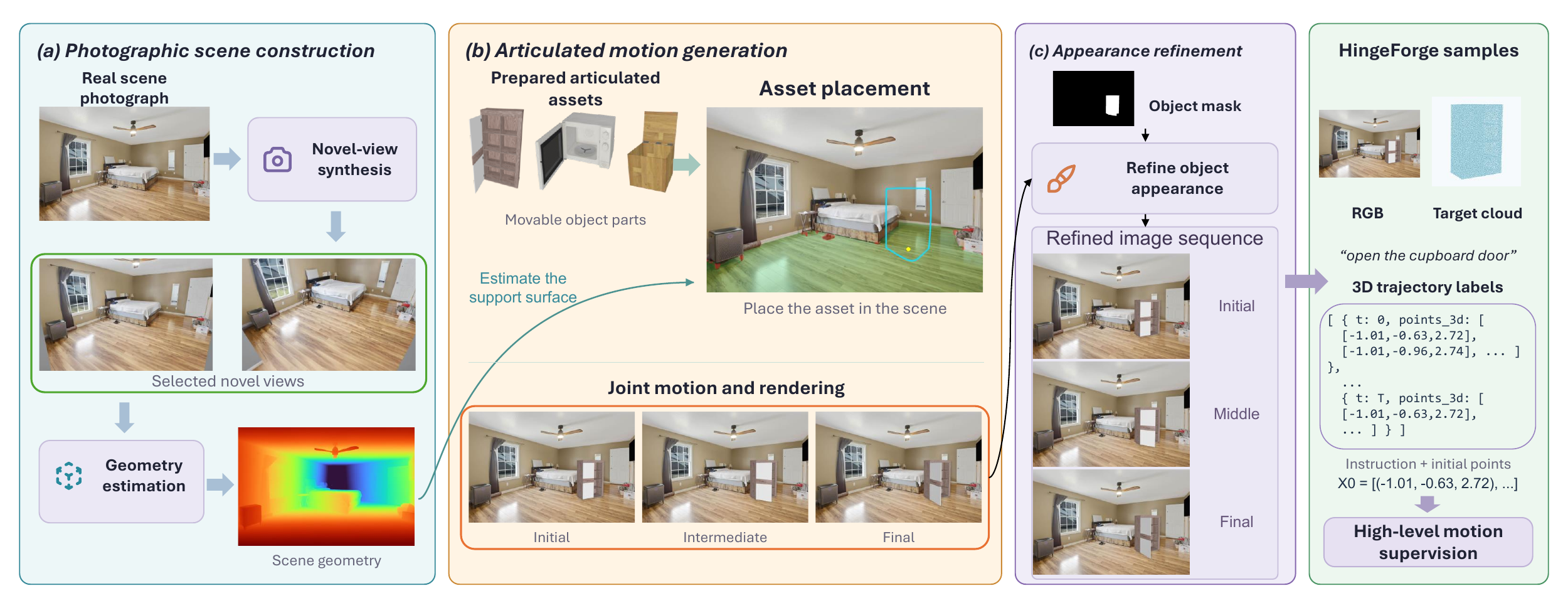}
    \caption{\textbf{\pipeline{}: Real-to-Sim motion data generation.} (a) Real photographs undergo novel-view synthesis and geometry estimation. (b) Articulated assets are placed on supporting surfaces and rendered along their joint motion. (c) Local image diffusion refines asset appearance within the photographic scene. Outputs include RGB observations, visible target clouds, and consistent 3D keypoint trajectories.}
    \label{fig:data_pipeline}
\end{figure*}

\section{Related Work}
\label{sec:related}

\paragraph{Hierarchical vision-language-action models.}
Foundation-model reasoning can guide robot execution through skill selection~\cite{ahn2022can}, programs~\cite{liang2023code}, and spatial objectives~\cite{huang2023voxposer,huang2024rekep}. ThinkAct learns visual latent plans~\cite{huang2026thinkact}, while DexVLA couples a VLM to a diffusion action expert~\cite{wen2025dexvla}. HAMSTER~\cite{li2025hamster} fine-tunes a VLM to predict 2D end-effector paths; 3D HAMSTER~\cite{hwang20263d} and GeneralVLA~\cite{ma2026generalvla} connect spatial trajectory planning with low-level control. Point trajectories also support policy learning and cross-domain transfer~\cite{wen2023any,xu2024flow}. General Flow and KAI~\cite{yuan2024general,li2026kai} use object-motion representations for manipulation. Building on hierarchical learning, we predict 3D hinged-part trajectories to guide a separate execution policy.

\paragraph{Spatial reasoning in vision-language models.}
SpatialVLM and RoboPoint~\cite{chen2024spatialvlm,yuan2024robopoint} learn spatial reasoning and affordances from synthesized supervision. RoboTracer and RoboBrain 2.5~\cite{zhou2026towards,tan2026robobrain} predict spatial traces represented by image-plane coordinates and absolute depth. VLM-3R~\cite{fan2026vlm} integrates reconstruction-derived geometry, while G$^2$VLM~\cite{hu2026g} unifies 3D reconstruction and spatial reasoning; Any3D-VLA~\cite{fan2026any3d} fuses point-cloud and image features for control. Geometric observations also support 3D manipulation policies~\cite{ze20243d,goyal2023rvt}. We combine spatial motion targets with geometric input to guide a separate policy.

\paragraph{Synthetic data pipelines.}
Simulation and domain randomization support scalable learning~\cite{james2020rlbench,xiang2020sapien,gu2023maniskill2,tobin2017domain,nasiriany2024robocasa}. MimicGen expands a small set of demonstrations~\cite{mandlekar2023mimicgen}, whereas RoboGen generates tasks and simulation environments for skill learning~\cite{wang2023robogen}. ACDC~\cite{dai2024automated} builds interactive digital cousins from images, and DRAWER~\cite{xia2025drawer} reconstructs articulated environments from videos of static scenes. Real2Render2Real~\cite{yu2025real2render2real} generates robot training data from object scans and human demonstration videos; AOMGen~\cite{wu2026aomgen} combines scene scans, robot demonstrations, and articulated-asset replacement. \pipeline{} targets high-level motion supervision: photographs and articulated assets yield diverse scene observations with geometric trajectory labels, without a recorded manipulation demonstration for each scene.

\section{\pipeline{}: Real-to-Sim Motion Data}
\label{sec:data}

\pipeline{} combines photographs of real scenes with controllable articulated assets to generate \emph{real-scene synthetic data} (Fig.~\ref{fig:data_pipeline}). Photographs provide natural textures, surrounding objects, and spatial layouts, while asset geometry provides consistent point correspondences and precise motion annotations. The pipeline comprises photographic scene construction, articulated motion generation, and appearance refinement.

\subsection{Photographic Scene Construction}
Stable Virtual Camera~\cite{zhou2025stable} generates images from different viewpoints. We select synthesized views alongside the original photograph. For each image, MoGe-2~\cite{wang2026moge} independently estimates depth, a 3D point map, and camera intrinsics for placement and rendering. We fit a supporting plane to points within a user-defined support region.

\subsection{Articulated Motion Generation}
Manually reviewed asset profiles specify scale, canonical orientation, moving meshes, the hinge axis and pivot, and the joint range. We place articulated assets on the estimated supporting plane, using manually specified placement regions to constrain their contact footprints. Positions and orientations are selected to provide spatial coverage and orientation diversity. Paired opening and closing tasks share a placement and traverse the joint range in opposite directions.

We sample $K$ contour points from a reviewed front-surface region or source-mesh edge loop at approximately uniform arc-length intervals, with a seed-dependent offset. Source-edge interpolation keeps the points on the asset surface and fixed in the part frame throughout each sequence. Optionally, fixing the sampling seed allows the same asset and part to reuse this point set across viewpoints, backgrounds, and motion directions, preserving correspondences under visual changes.

We linearly interpolate joint states between the configured endpoints. Let $\mathbf{p}_i$ denote a local point after applying the asset scale, $\mathbf{T}_t$ the part-to-world rigid transformation at time $t$, and $\mathbf{C}$ the camera-to-world transformation. The corresponding camera-frame annotation is
\begin{equation}
    \begin{bmatrix}\mathbf{x}_{t,i}\\1\end{bmatrix}
    = \mathbf{C}^{-1}\mathbf{T}_t
      \begin{bmatrix}\mathbf{p}_i\\1\end{bmatrix}.
    \label{eq:points}
\end{equation}
A physically based renderer uses the joint state, estimated camera, and background depth to generate the asset image and visible-object mask. We composite the asset onto the photograph with an approximate contact shadow. Target clouds are constructed independently by sampling the asset surface, projecting the samples into the camera, and retaining visible points through per-pixel nearest-depth selection and background-depth filtering. RGB images, target clouds, and keypoint annotations share the same camera geometry.

\subsection{Appearance Refinement}
We use local Stable Diffusion inpainting~\cite{rombach2022high} to refine asset appearance. The union of sequence masks defines a fixed crop covering the motion. Inpainting uses a shared random seed and object-derived editing masks. The refined-minus-rendered residual is blended into the composite through an inward-feathered visibility mask. Paired closing sequences can reuse opening residuals in reverse order with independently rendered closing geometry. Appearance updates remain within the visible object region, retaining the rendered geometry and trajectory annotations.

During generation, we check support, clearance, scene intersections, and image coverage throughout the motion; before export, we check sequence completeness and geometric annotation consistency. Each accepted sequence provides RGB frames, visible target clouds, camera parameters, and persistent 3D keypoint trajectories, together with an instruction identifying the object and moving part. These outputs combine photographic scene complexity with controlled articulated motion and aligned geometric annotations.

\section{HingeTrace: From Object Motion to Action}
\label{sec:model}

\begin{figure*}[!tb]
    \centering
    \includegraphics[width=\textwidth]{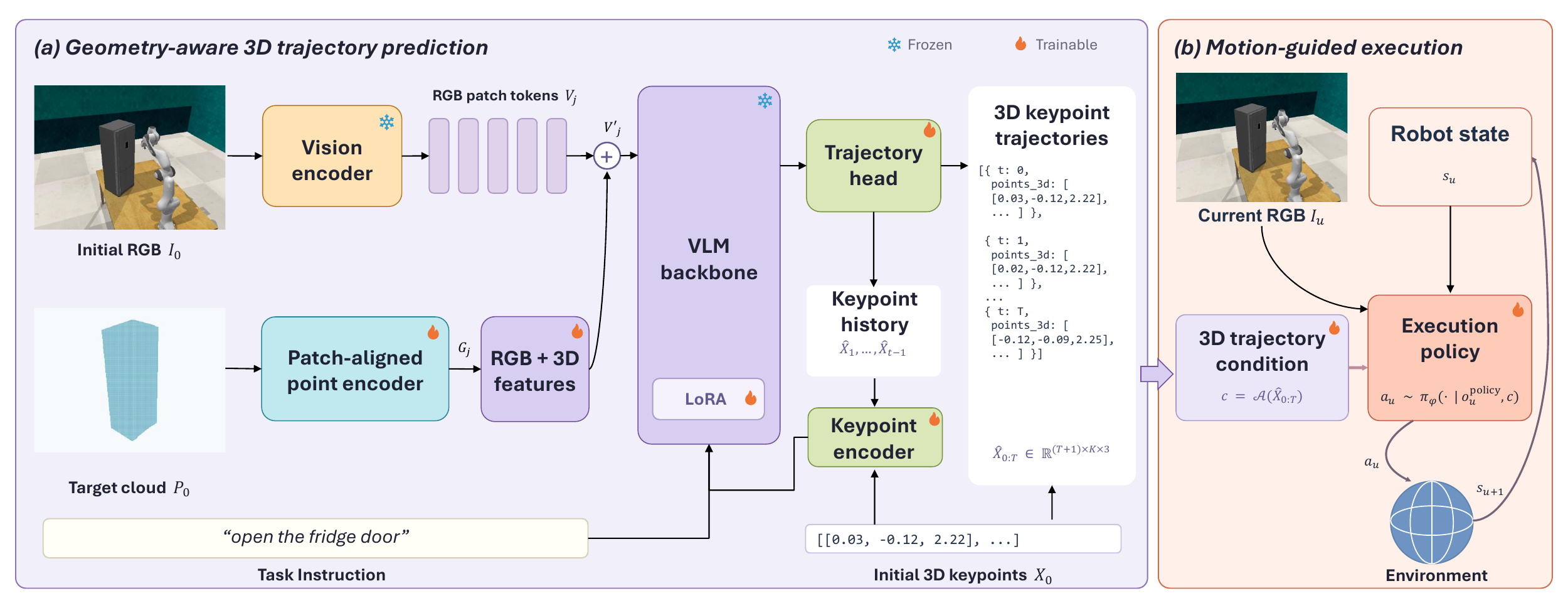}
    \caption{\textbf{\method{}: Geometry-aware motion prediction and execution.} Patch-aligned point features enrich the VLM. A trajectory head predicts the next keypoint state, which is encoded into the history for subsequent predictions. Prepending the observed initial state gives the complete 3D trajectory used to condition execution.}
    \label{fig:hierarchical_model}
\end{figure*}

\method{} adapts pretrained visual-language knowledge to object-motion prediction and uses the predicted trajectory to condition an execution policy (Fig.~\ref{fig:hierarchical_model}). Simulated and real-scene synthetic motion data train the high-level predictor; robot demonstrations train execution. Their shared interface describes how the selected part should move in 3D.

\subsection{Object Motion as an Intermediate Representation}
Given an initial image $I_0$, instruction $l$, target cloud $P_0\in\R^{N\times3}$, and initial part keypoints $X_0\in\R^{K\times3}$, we predict $\widehat{X}_{1:T}\in\R^{T\times K\times3}$. Each row $\widehat{\mathbf{x}}_{t,i}$ tracks persistent point $i$ at motion step $t$ in the initial camera frame. Multiple points jointly describe the part's displacement and changing orientation. The instruction specifies the desired change, while the initial geometry grounds it in the selected object. This representation connects a prediction task shared by both data sources to robot-specific execution.

For a revolute part, the geometric meaning of the representation can be seen by writing a point's motion around a unit hinge axis $\mathbf{a}$ through pivot $\mathbf{h}$:
\begin{equation}
 \mathbf{x}_{t,i}=\mathbf{h}+\mathcal{R}_{a}(q_t-q_0)
 (\mathbf{x}_{0,i}-\mathbf{h}),
 \label{eq:hinge_interpretation}
\end{equation}
where $q_t$ is the joint angle and $\mathcal{R}_{a}$ denotes rotation about $\mathbf{a}$, with all geometric quantities expressed in the observation camera frame. Points at different distances from the hinge trace different arcs, jointly describing the moving surface. This equation defines the geometry of the supervision; the predictor learns point coordinates directly, using $X_0$ to identify the tracked part points rather than requiring hinge parameters as input.

\subsection{Geometry-Grounded Autoregressive Prediction}
\paragraph{Visual and geometric context.}
Qwen3-VL~\cite{bai2025qwen3} supplies the visual-language backbone. Inspired by the patch-aligned geometric fusion in Any3D-VLA~\cite{fan2026any3d}, we use a trainable pointwise encoder to map XYZ coordinates to features. Camera intrinsics associate points with Qwen's merged image patches; mean pooling and a linear projection yield a geometric feature $G_j$ aligned with visual token $V_j$. We fuse them through
\begin{equation}
 V'_j=V_j+m_j F_{\mathrm{geo}}([V_j;G_j]),
 \label{eq:feature_fusion}
\end{equation}
where $m_j$ indicates whether patch $j$ contains valid target points, $[\cdot;\cdot]$ denotes feature concatenation, and $F_{\mathrm{geo}}$ is a learned residual projection with a zero-initialized output layer. The residual integrates aligned point-cloud geometry into the corresponding RGB token; patches without target points retain their original visual features.

The projection establishes a local correspondence between the two modalities: points observed in the same image patch contribute to the same geometric feature. Fusion therefore preserves the spatial organization of the visual sequence, while retaining image context around the target. The resulting tokens combine appearance with observed surface geometry before entering the language backbone. This gives motion prediction access to geometric evidence at the image locations where the object is observed.

\paragraph{Autoregressive decoding.}
A keypoint encoder embeds each ordered point set into a motion token. The language backbone combines these tokens with the initial image, instruction, and geometric context $\mathcal{H}$; a trajectory head predicts the next complete point set. Starting from $\widehat{X}_0=X_0$, the predictor recursively computes
\begin{equation}
 \widehat{X}_t=f_\theta\bigl(\mathcal{H},\widehat{X}_{0:t-1}\bigr),
 \qquad t=1,\ldots,T.
 \label{eq:autoregressive}
\end{equation}
Each prediction extends the motion using the initial observation and generated history. The resulting sequence provides a spatial description of the desired part motion for the execution policy.

At each step, the keypoint encoder processes the coordinates of all tracked points together, preserving their order within the part. The trajectory head outputs the next complete configuration from the corresponding language-model hidden state. That configuration is re-encoded and appended to the motion history, so subsequent predictions condition on the previously generated part states. The image and instruction remain fixed throughout this rollout. This separates the temporal evolution of the object from the visual context and allows one initial observation to specify a complete motion sequence.

\subsection{Learning from Object Motion}
We jointly train the high-level predictor on RLBench simulation and \pipeline{} real-scene synthetic data. Both sources provide object-motion supervision without requiring robot action labels. We freeze the pretrained vision and language backbone weights, adapting the language model through LoRA~\cite{hu2021lora} while training the geometric branch, keypoint encoder, and trajectory head. During training, we apply random perturbation augmentation to ground-truth keypoint histories; at inference, the predictor autoregressively uses its own predictions.

The objective combines position and adjacent-step displacement supervision:
\begin{equation}
 \loss_{\mathrm{traj}}=\loss_{\mathrm{pos}}+\lambda_\Delta\loss_{\mathrm{disp}}.
 \label{eq:trajectory_loss}
\end{equation}
Both terms use Smooth L1. The position loss matches predicted keypoints to their targets, while the displacement loss matches differences between successive predicted states to the corresponding ground-truth differences. Together, they supervise point locations and the direction and extent of local motion.

\subsection{Trajectory-Conditioned Execution}
Prepending $X_0$ gives $\widehat{X}_{0:T}=[X_0;\widehat{X}_{1:T}]$, encoded as the policy condition $c=\mathcal{A}(\widehat{X}_{0:T})$. At control step $u$, the policy acts as
\begin{equation}
 a_u\sim\pi_\phi\bigl(\,\cdot\mid o_u^{\mathrm{policy}},c\bigr),
 \label{eq:policy_condition}
\end{equation}
where $o_u^{\mathrm{policy}}=(I_u,s_u)$ comprises current RGB observations and robot state, and $\mathcal{A}$ encodes the complete trajectory. Robot demonstrations train execution separately from the motion predictor.

The motion condition specifies a sequence of desired part configurations, while the policy uses updated observations to select robot actions. The motion index $t$ and control index $u$ serve different roles: predicting a keypoint state does not prescribe a particular robot command or require one action per trajectory step.

\section{Experiments}
\label{sec:experiments}
We evaluate three aspects of \method{}: the benefit of 3D trajectory supervision, the contribution of point-cloud input, and generalization to new backgrounds and assets. We then compare trajectory-guided and unguided policies in RLBench to assess the value of 3D trajectories for manipulation.

\subsection{Experimental Setup}
\label{sec:experimental_setup}

\paragraph{Data and models.}
All trained predictors use Qwen3-VL-4B~\cite{bai2025qwen3} and are jointly trained on 8,100 RLBench simulation sequences and 8,700 \pipeline{} real-scene synthetic sequences, totaling 16,800 training sequences. Standard evaluation covers Simulation, with unseen viewpoints and object poses, and Real-scene, with held-out views and placements of training backgrounds. Zero-shot evaluation considers new backgrounds and new assets with new backgrounds; the asset variants change appearance and materials. GPT-5.6-Sol and GPT-6-Sol are compared in both zero-shot settings.

\paragraph{Prediction protocol.}
Each predictor receives the initial image, instruction, and initial keypoints; \method{} additionally receives the target-object point cloud. We compare separately trained RGB-to-2D, RGB-to-3D, and RGB+point-cloud-to-3D predictors using corresponding trajectory data. Predictions are generated autoregressively from the initial observation. Zero-shot evaluation uses the trained models without further adaptation.

\paragraph{Metrics.}
ADE measures the mean Euclidean error over future keypoints, and FDE measures the error at the final step. We report 3D errors in centimeters and image-plane errors in pixels. PCK measures the percentage of correctly predicted keypoints within a distance threshold $\delta$:

\begin{equation}
 \mathrm{PCK}_{\delta}=\frac{100}{NTK}
 \sum_{n=1}^{N}\sum_{t=1}^{T}\sum_{i=1}^{K}
 \mathbf{1}\!\left[\left\|\widehat{\mathbf{x}}^{(n)}_{t,i}
 -\mathbf{x}^{(n)}_{t,i}\right\|_2\leq\delta\right].
 \label{eq:pck}
\end{equation}
Here, $N$, $T$, and $K$ denote the number of test sequences, future steps, and keypoints, respectively; $\mathbf{1}[\cdot]$ is the indicator function. We report PCK at $\delta=3$ and $5$ cm, excluding the given initial state.

\subsection{Benefits of 3D Trajectory Supervision}
\label{sec:output_supervision}

We separately fine-tune Qwen3-VL-4B on 2D trajectories as an RGB-to-2D baseline. The RGB-to-3D variant learns corresponding examples with 3D trajectory targets. We project 3D outputs using each sample's calibration and evaluate both against identical pixel targets. Table~\ref{tab:vlm_projection} compares this trained 2D baseline with variants that replace its learning target with 3D motion and add point-cloud input. The trained 2D predictor is a separate baseline; the final row is the complete \method{} model.

With RGB input, 3D supervision reduces image-plane ADE by 72.4\% on Simulation and 77.2\% on Real-scene relative to direct 2D learning. FDE decreases from 37.80 to 12.03 pixels and from 45.76 to 11.30 pixels, respectively. The improvement covers both the full trajectory and its endpoint, showing that learning 3D motion benefits prediction even when evaluated in the image plane.

\begin{table}[htbp]
 \centering\small
 \caption{\textbf{3D trajectory supervision.} Pixel errors ($\downarrow$). 2D FT denotes a separately fine-tuned 2D baseline. Subsequent variants use 3D targets, then point clouds; the final row is \method{}.}
 \label{tab:vlm_projection}
 \setlength{\tabcolsep}{3pt}\renewcommand{\arraystretch}{1.12}
 \begin{tabular*}{\columnwidth}{@{\extracolsep{\fill}}llcc@{}}
 \toprule
 Model & Input & ADE (px) & FDE (px) \\
 \midrule
 \multicolumn{4}{@{}l}{\textit{Simulation}} \\
 Qwen3-VL-4B (2D FT) & RGB & 24.20 & 37.80 \\
 + 3D supervision & RGB & 6.67 & 12.03 \\
 + Point cloud (ours) & RGB+PC & \textbf{6.66} & \textbf{11.94} \\
 \midrule
 \multicolumn{4}{@{}l}{\textit{Real-scene}} \\
 Qwen3-VL-4B (2D FT) & RGB & 27.44 & 45.76 \\
 + 3D supervision & RGB & 6.25 & 11.30 \\
 + Point cloud (ours) & RGB+PC & \textbf{5.23} & \textbf{9.29} \\
 \bottomrule
 \end{tabular*}
\end{table}

For articulated objects, image-plane motion depends on both articulation and viewpoint: a door rotating toward the camera can undergo substantial displacement while tracing a short pixel path. A 3D target retains depth changes alongside lateral movement, providing spatial information that relates the initial part geometry to its subsequent motion. This offers a more informative learning target for the VLM. The RGB-only comparison attributes the observed benefit to 3D supervision before introducing point-cloud input.

\begin{figure*}[!tb]
 \centering
 \includegraphics[width=\textwidth]{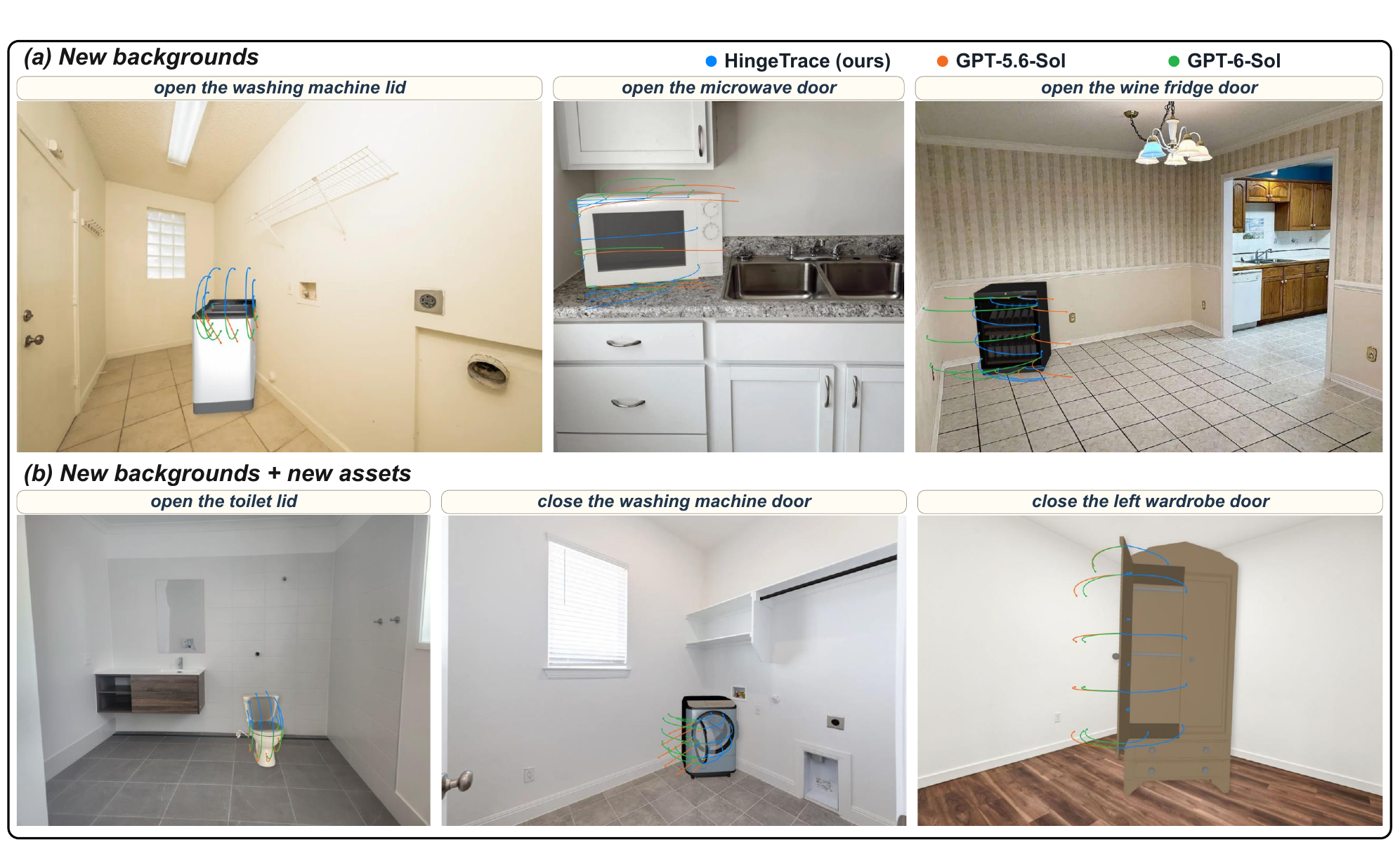}
 \caption{\textbf{Zero-shot trajectory prediction across visual changes.} Examples on (a) new backgrounds and (b) new backgrounds with new assets. Blue, orange, and green curves show predictions from \method{}, GPT-5.6-Sol, and GPT-6-Sol, respectively. Each curve tracks one keypoint over time; the instruction appears above each scene.}
 \label{fig:zeroshot_qualitative}\label{fig:geometry_qualitative}
\end{figure*}

\subsection{Point-Cloud Conditioning}
\label{sec:point_cloud_ablation}

Having established the benefit of 3D trajectory supervision, we keep the 3D output and examine its geometric input. We compare the RGB-only 3D predictor with \method{}, which additionally observes the target-object cloud. Both receive initial 3D keypoints and predict the same trajectories. Table~\ref{tab:motion_prediction} compares their camera-space accuracy on the standard tests.

\begin{table}[htbp]
 \centering\small
 \caption{\textbf{Point-cloud conditioning.} Camera-space errors in cm ($\downarrow$); PCK in \% ($\uparrow$). Both variants learn 3D trajectories.}
 \label{tab:point_ablation}\label{tab:motion_prediction}
 \setlength{\tabcolsep}{3pt}\renewcommand{\arraystretch}{1.10}
 \begin{tabular*}{\columnwidth}{@{\extracolsep{\fill}}lccccc@{}}
 \toprule
 & & & & \multicolumn{2}{c}{PCK (\%)} \\
 \cmidrule(l){5-6}
 Model & Input & \shortstack{ADE\\(cm)} & \shortstack{FDE\\(cm)} & 3 cm & 5 cm \\
 \midrule
 \multicolumn{6}{@{}l}{\textit{Simulation}} \\
 Qwen3-VL-4B & RGB & 1.534 & 2.731 & 87.66 & 97.98 \\
 + Point cloud & RGB+PC & \textbf{1.525} & \textbf{2.711} & \textbf{88.17} & \textbf{98.18} \\
 \midrule
 \multicolumn{6}{@{}l}{\textit{Real-scene}} \\
 Qwen3-VL-4B & RGB & 3.219 & 5.883 & 62.12 & 80.21 \\
 + Point cloud & RGB+PC & \textbf{2.784} & \textbf{4.955} & \textbf{67.12} & \textbf{85.30} \\
 \bottomrule
 \end{tabular*}
\end{table}

The predictors perform similarly on Simulation. On Real-scene, point-cloud input reduces ADE from 3.219 to 2.784 cm (13.5\%) and FDE from 5.883 to 4.955 cm (15.8\%). PCK improves by 5.00 and 5.08 percentage points at 3 and 5 cm. Observed surface geometry complements visual-semantic features when predicting part motion in complex photographic scenes.

\paragraph{Surface geometry complements sparse keypoints.}
The FDE reduction indicates more accurate final point locations. Initial keypoints already specify the tracked locations in both variants; the additional cloud supplies surrounding surface geometry beyond those sparse anchors. This distinction matters for articulated motion, where similar initial point layouts can occur under different object orientations and visible surface configurations.

\subsection{Zero-Shot Visual Generalization}
\label{sec:prediction_generalization}

We evaluate the complete \method{} model on new backgrounds and new assets with new backgrounds (Table~\ref{tab:zeroshot_prediction}). ADE is 3.556 cm on new backgrounds and 3.939 cm under the combined shift, with PCK@5\,cm of 78.11\% and 72.87\%, respectively. These results demonstrate transfer across changes in scene context and target appearance.

New backgrounds change scene textures, nearby objects, and layout. The new-asset setting further changes the target appearance while keeping the desired motion consistent with the paired background examples. Together, these settings assess whether the predictor can retain 3D trajectory accuracy as both the surrounding scene and the target appearance change.

Adding the asset variation increases ADE by 0.383 cm and FDE by 0.791 cm relative to the new-background setting, while PCK@5\,cm decreases by 5.24 percentage points. The predictor retains most of its accuracy under the combined shift. Geometric conditioning provides spatial evidence beyond appearance, while image features and the instruction specify the task context.

\begin{table}[htbp]
 \centering\small
 \caption{\textbf{Zero-shot 3D prediction.} Errors in cm ($\downarrow$); PCK in \% ($\uparrow$). GPT uses RGB and initial correspondences; \method{} additionally uses point clouds.}
 \label{tab:zeroshot_prediction}
 \setlength{\tabcolsep}{4pt}\renewcommand{\arraystretch}{1.10}
 \begin{tabular*}{\columnwidth}{@{\extracolsep{\fill}}lcccc@{}}
 \toprule
 & & & \multicolumn{2}{c}{PCK (\%)} \\
 \cmidrule(l){4-5}
 Model & \shortstack{ADE\\(cm)} & \shortstack{FDE\\(cm)} & 3 cm & 5 cm \\
 \midrule
 \multicolumn{5}{@{}l}{\textit{New backgrounds}} \\
 GPT-5.6-Sol & 17.215 & 29.303 & 29.09 & 40.48 \\
 GPT-6-Sol & 21.917 & 38.033 & 21.76 & 30.87 \\
 \method{} & \textbf{3.556} & \textbf{6.442} & \textbf{56.74} & \textbf{78.11} \\
 \midrule
 \multicolumn{5}{@{}l}{\textit{New assets + backgrounds}} \\
 GPT-5.6-Sol & 17.561 & 29.521 & 31.10 & 43.10 \\
 GPT-6-Sol & 19.453 & 34.127 & 24.26 & 34.10 \\
 \method{} & \textbf{3.939} & \textbf{7.233} & \textbf{52.02} & \textbf{72.87} \\
 \bottomrule
 \end{tabular*}
\end{table}

The GPT baselines receive the initial RGB image, instruction, and pixel--3D correspondences without prediction examples. On the same new-background sequences, their ADEs are 17.215 and 21.917 cm, compared with 3.556 cm for \method{}. Learning object motion with geometric conditioning yields more accurate 3D predictions than prompting these general-purpose models.

The advantage persists when both the asset appearance and background change. \method{} achieves an ADE of 3.939 cm, compared with 17.561 and 19.453 cm for GPT-5.6-Sol and GPT-6-Sol, reducing error by 77.6\% and 79.8\%. The gains therefore cover both the evolving motion and the final configuration under the combined visual shift.

The two PCK thresholds further distinguish coarse localization from more precise motion prediction. Under new backgrounds, \method{} places 56.74\% of future keypoints within 3 cm of their targets, compared with 29.09\% for the stronger GPT baseline at this threshold. Under the combined visual shift, the corresponding values are 52.02\% and 31.10\%. The stricter threshold shows that the gain also extends to predictions within a smaller neighborhood of the target. This precision is relevant to the downstream interface, where the trajectory specifies a sequence of target part configurations rather than only a general direction of movement.

Figure~\ref{fig:geometry_qualitative} overlays projected point tracks on the same observation. The shared camera exposes differences in motion direction, extent, and projected shape. \method{} follows the articulated motion more closely in these examples; the quantitative tables summarize performance across all evaluated sequences.

\subsection{Closed-Loop Manipulation}

We evaluate ACT~\cite{zhao2023learning} in RLBench~\cite{james2020rlbench} under four guidance conditions: no trajectory guidance, ground-truth 2D trajectories, ground-truth 3D trajectories, and 3D trajectories predicted by \method{}. The two ground-truth references compare the utility of 2D and 3D trajectory guidance. The predicted-trajectory condition evaluates the complete hierarchical framework. All policies receive current RGB observations and robot state during execution.

\paragraph{Evaluation protocol.}
Closed-loop evaluation spans multiple camera viewpoints and object poses, with success rates measured for all four policies on the same 375 episodes.

\begin{table}[htbp]
 \centering\small
 \caption{\textbf{Closed-loop success on RLBench.} Results over 375 episodes. GT denotes ground-truth trajectories; \method{} provides predicted 3D trajectories.}
 \label{tab:rlbench_tasks}\label{tab:guidance_dimension}
 \setlength{\tabcolsep}{3pt}\renewcommand{\arraystretch}{1.12}
 \begin{tabular*}{\columnwidth}{@{\extracolsep{\fill}}lcc@{}}
 \toprule
 Policy & Successes & Rate (\%) $\uparrow$ \\
 \midrule
 ACT (RGB) & 108/375 & 28.80 \\
 + 2D trajectories (GT) & 119/375 & 31.73 \\
 + \method{} & 163/375 & 43.47 \\
 + 3D trajectories (GT) & 176/375 & \textbf{46.93} \\
 \bottomrule
 \end{tabular*}
\end{table}

Ground-truth 3D guidance achieves 46.93\% success, compared with 31.73\% for ground-truth 2D guidance and 28.80\% for RGB-only ACT (Table~\ref{tab:rlbench_tasks}). The 15.2-percentage-point advantage over 2D guidance demonstrates the value of preserving 3D motion information at the policy interface. Depth and metric displacement describe the intended object movement beyond its image-plane path, providing a more informative condition for execution.

The ground-truth comparison is particularly informative because both conditions describe the correct object motion. The lower success of 2D guidance therefore does not arise from an inaccurate high-level 2D predictor. Instead, the difference concerns how that motion is presented to the execution policy. Across the evaluated viewpoints and object poses, retaining depth makes the desired part configurations directly available in three dimensions. This complements the prediction experiments by evaluating the representation at the point where motion guidance must be converted into robot actions.

Using \method{} predictions yields 43.47\% success, exceeding RGB-only ACT by 14.67 percentage points and ground-truth 2D guidance by 11.73 points. The remaining 3.47-point gap to ground-truth 3D guidance is consistent with errors in the predicted trajectories. Together with the zero-shot prediction results, this small performance gap supports the predictor's generalization: its learned motion guidance remains useful for execution in the test scenarios.

This experiment connects two distinct sources of supervision. The high-level predictor learns object motion without robot-action labels, whereas ACT learns execution from demonstrations. Predicted and ground-truth 3D trajectories use the same policy interface. Predicted guidance preserves 80.9\% of the improvement obtained with ground-truth 3D trajectories, supporting the transfer of motion knowledge from action-free data to robot execution through a separately trained policy.

\section{Conclusion}
We presented \method{}, which guides articulated manipulation through geometry-grounded 3D part-keypoint prediction. \pipeline{} supplies complementary real-scene synthetic supervision without robot-action labels. Our results support 3D motion learning and point-cloud input as complementary sources of transferable guidance.

In RLBench, \method{}'s predicted 3D trajectories raise ACT success from 28.80\% to 43.47\% over 375 evaluation episodes, exceeding the 31.73\% achieved with ground-truth 2D guidance. This interface connects action-free motion learning with demonstration-based robot execution. The framework separates what should happen to the object from how a robot realizes that change, making geometric motion labels usable beyond robot demonstration datasets.

\FloatBarrier
\section*{LLM Usage Statement}
We used OpenAI Codex and GPT to assist with language polishing, grammatical corrections, and manuscript revision, as well as the development and checking of scripts for data generation, analysis, and visualization. The authors reviewed the assisted outputs and take responsibility for the final manuscript, methodology, and experimental results.

\begingroup
\small
\bibliographystyle{ieeenat_fullname}
\bibliography{references}
\endgroup
\maketitlesupplementary
\appendix
\raggedbottom
\renewcommand{\dbltopfraction}{0.95}
\renewcommand{\textfraction}{0.05}
\counterwithin{figure}{section}
\counterwithin{table}{section}
\renewcommand{\thefigure}{\thesection\arabic{figure}}
\renewcommand{\thetable}{\thesection\arabic{table}}
\section{Training and Execution Details}
\subsection{High-Level Predictors}
The high-level predictor in HingeTrace uses Qwen3-VL-4B-Instruct~\cite{bai2025qwen3}. HingeTrace, RGB-to-3D, and RGB-to-2D are evaluated after ten epochs (3,940 updates). Training combines 8,100 RLBench simulation sequences with 8,700 real-scene synthetic sequences generated by HingeForge. Each predictor forecasts the trajectories of $K=10$ keypoints over $T=15$ future steps. For HingeTrace-guided execution, we prepend the observed initial keypoints $X_0$ to the predicted 3D sequence, yielding a complete 16-step trajectory.

We freeze the pretrained vision and language backbone parameters and train LoRA adapters~\cite{hu2021lora}, the keypoint encoder, and the trajectory head. HingeTrace additionally trains its pointwise encoder and point-cloud--image fusion branch. LoRA uses rank $r=64$, scaling parameter $\alpha=128$, and dropout 0.05, targeting the attention projections and the language feed-forward projections. Training is distributed across seven GPUs with an effective batch size of 128. Learning rates are $4\times10^{-5}$ for LoRA and $2\times10^{-3}$ for the task-specific modules, with weight decay 0.01 and gradient clipping at 2.0.

All three predictors use AdamW with 197 warmup steps (5\% of training), followed by cosine decay to 10\% of the peak learning rates at step 3,940.

\paragraph{Geometry and coordinates.} The target-object point-cloud cache contains at most 4,096 visible points from the initial observation. The pointwise encoder has a hidden dimension of 128 and an output feature dimension of 384; the fusion residual has a hidden dimension of 512 and a zero-initialized output layer. Patches without geometric points retain their RGB features. Keypoints are normalized by the initial point-set mean and maximum radius, while the point cloud uses its own initial geometry. The RGB-to-2D predictor centers pixel coordinates and normalizes them by the maximum image side.

\paragraph{Position and displacement supervision.} Let $\widetilde X$ denote normalized training coordinates and $\ell$ the coordinate-wise Smooth L1 loss averaged over keypoints and coordinate channels. For a complete target sequence, the losses are
\begin{align}
\mathcal L_{\mathrm{pos}}&=\frac{1}{T}\sum_{t=1}^{T}\ell(\widehat{\widetilde X}_t,\widetilde X_t),\\
\mathcal L_{\mathrm{disp}}&=\frac{1}{T-1}\sum_{t=1}^{T-1}\ell(\widehat{\widetilde X}_{t+1}-\widehat{\widetilde X}_t,\widetilde X_{t+1}-\widetilde X_t).
\end{align}
The two terms have equal weight and Smooth L1 transition parameter $\beta=1$. Displacement supervision compares keypoints at adjacent future steps, excluding the given initial keypoints. Losses are averaged over valid steps and adjacent-step pairs. Training histories receive point perturbations with radius 5\,mm for 3D or 5 pixels for 2D, applied to independently selected frames with probability 0.5. Inference is fully autoregressive.

\subsection{Execution Policies}
ACT~\cite{zhao2023learning} is trained independently on 1,500 view sequences for 2,000 epochs (24,000 updates), sampling one starting point from each sequence per epoch. The effective batch size is 128, the action horizon is 20, and RGB observations are resized to $224\times224$. Training uses a learning rate of $2\times10^{-4}$, weight decay of 0.05, OneCycleLR with a 0.15 rising fraction, and gradient clipping at 1.0. The KL and position losses each have weight 10.

The execution policies receive current RGB observations, world-frame robot state, and a learned task embedding. They are supervised using recorded future end-effector poses in the world frame, gripper states, and collision-related action fields, with rotations represented in 6D. The 2D- and 3D-guided policy variants encode 16-step keypoint trajectories: 3D trajectories are transformed from the initial camera frame into the world frame using the saved calibration and normalized by fixed per-task training bounds, while 2D trajectories are normalized by image dimensions. All evaluations use fixed epoch-2,000 policy checkpoints, with predicted and ground-truth 3D guidance sharing the same world-frame ACT weights. During execution, the complete keypoint trajectory remains fixed, while RGB observations and robot state are updated at each control step. Control steps need not correspond one-to-one with keypoint prediction steps.

\section{Additional Closed-Loop Experiments}
We extend the main-paper evaluation to examine robustness to viewpoint, appearance, and geometry changes. The additional conditions include an original-camera control, stronger camera perturbations, and object and scene variations. All evaluations use the epoch-10 high-level predictor and fixed epoch-2,000 execution policies.

\subsection{Experimental Setup and Overall Results}
The reference condition, termed \emph{camera perturbation (main paper)}, contains 375 episodes: 15 tasks, five demonstrations per task, and five camera views per demonstration. We compare ACT (RGB) without trajectory guidance, ACT with ground-truth 2D trajectories, ACT with HingeTrace-predicted 3D trajectories, and ACT with ground-truth 3D trajectories. The two 3D conditions share the same ACT weights. All methods use the same episodes within each condition.

\begin{figure*}[!tb]\centering
\includegraphics[width=\textwidth]{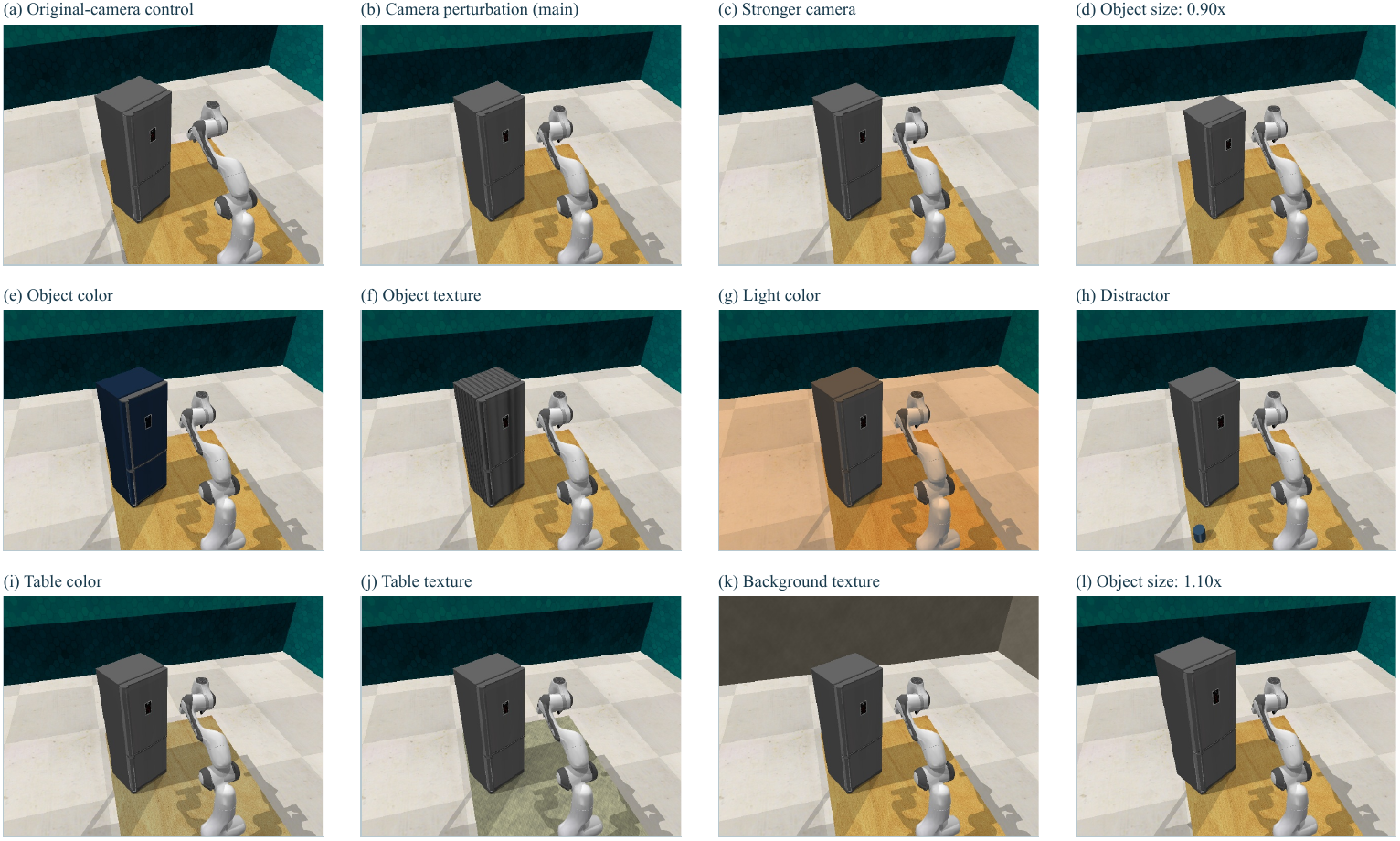}
\caption{Visual examples of every single-factor perturbation. Panels (a)--(c) compare the original-camera control, main-paper camera perturbation, and stronger camera perturbation. Panels (e)--(k) show the seven individual appearance and scene changes applied to the main-paper setting. Panels (d) and (l) illustrate the smallest and largest object scales, using newly collected demonstrations. All panels show recorded initial RGB observations at their full field of view and native aspect ratio.}
\label{fig:perturbation_examples}
\end{figure*}

The perturbation families follow the camera, object, and scene factors studied in Colosseum~\cite{pumacay2024colosseum}. We adopt this factor-wise perturbation design for our articulated tasks, with the task-specific parameters detailed below. Figure~\ref{fig:perturbation_examples} illustrates every single-factor setting. For appearance variants, recorded robot demonstrations, object motion, and camera calibration are retained while observations are re-rendered. Camera variants retain the demonstration and update the observation geometry. Size variants use newly collected successful scripted demonstrations for the scaled assets. All success rates are computed from the recorded per-episode success flag; unsuccessful episodes, including timeouts, remain in the denominator.

\paragraph{Overall results.} Across the 13 conditions in Table~\ref{tab:all_closed_loop}, mean success rates are 41.81\% for HingeTrace, 28.10\% for ACT, 29.25\% for GT 2D guidance, and 44.76\% for GT 3D guidance. HingeTrace exceeds ACT and GT 2D guidance in every condition, extending the main-paper result across viewpoint, appearance, and size changes.

\begin{table*}[!tb]
\centering\small
\caption{Closed-loop success rates (\%) on 375 episodes per condition. ACT denotes RGB-only ACT; GT 2D and GT 3D denote ACT with ground-truth trajectories, and HingeTrace denotes ACT with 3D trajectories predicted by the high-level predictor. The main-paper condition already includes camera perturbations; the supplement adds its original-camera control, stronger camera perturbations, and object/scene variations. Avg. is the equally weighted mean over all 13 listed conditions, including the original-camera control.}
\label{tab:all_closed_loop}
\begin{tabular}{lrrrr}
\toprule
Perturbation & ACT & GT 2D & HingeTrace & GT 3D \\
\midrule
\multicolumn{5}{l}{\textit{\textbf{Camera}}} \\
Camera perturbation (main paper) & 28.80 & 31.73 & 43.47 & 46.93 \\
Original-camera control & 36.53 & 30.93 & 40.80 & 45.33 \\
Stronger camera perturbation & 30.93 & 29.60 & 43.20 & 43.73 \\
\midrule
\multicolumn{5}{l}{\textit{\textbf{Object}}} \\
Object color & 30.40 & 29.60 & 41.60 & 45.33 \\
Object texture & 27.20 & 31.20 & 42.67 & 46.13 \\
Object size & 28.00 & 27.47 & 35.73 & 35.73 \\
\midrule
\multicolumn{5}{l}{\textit{\textbf{Table}}} \\
Table color & 30.93 & 30.13 & 43.20 & 46.40 \\
Table texture & 22.13 & 30.13 & 43.20 & 46.67 \\
\midrule
\multicolumn{5}{l}{\textit{\textbf{Scene}}} \\
Light color & 24.00 & 25.87 & 42.40 & 46.13 \\
Distractor & 30.13 & 33.07 & 44.00 & 44.27 \\
Background texture & 29.33 & 28.00 & 40.53 & 46.13 \\
\midrule
\multicolumn{5}{l}{\textit{\textbf{Combined perturbations}}} \\
Object texture + light + distractor & 25.33 & 25.60 & 40.80 & 45.07 \\
Table texture + color + background & 21.60 & 26.93 & 41.87 & 44.00 \\
\midrule
\textbf{Avg.} & \textbf{28.10} & \textbf{29.25} & \textbf{41.81} & \textbf{44.76} \\
\bottomrule
\end{tabular}

\end{table*}

\subsection{Robustness to Camera-Pose Changes}
The original-camera control restores the reference training-view camera poses for the same demonstrations. The main-paper cameras were constructed by changing object-relative azimuth, elevation, and distance, followed by small translations and visibility adjustments. The 75 initially perturbed camera views used azimuth changes of $3$--$5^\circ$, elevation changes of $2$--$4^\circ$, and distance changes of 3--6\%, with horizontal translations of 1--3\,cm and vertical translations of 0.5--2\,cm. Additional views complete the five-view set with adjustments for valid framing.

The stronger condition expands the camera displacement relative to the original-camera reference with a nominal factor of 1.3, followed by visibility and clearance adjustments. Relative to the original cameras, the main-paper setting has a median camera-center displacement of 13.85\,cm (range 2.86--31.30\,cm) and a median relative rotation of $5.22^\circ$ (range $0.79$--$10.01^\circ$). The stronger setting increases these medians to 18.08\,cm (range 3.72--37.73\,cm) and $6.79^\circ$ (range $1.02$--$13.02^\circ$). These statistics are computed from the final camera extrinsics and include the adjustments made to keep the manipulation visible.

HingeTrace maintains success rates of 43.47\% and 43.20\% under the main-paper and stronger camera perturbations, respectively. Its gains over ACT are 14.67 and 12.27 percentage points, compared with 4.27 points in the original-camera control. The stable success rates show that 3D keypoint guidance remains effective as the viewpoint changes.

\subsection{Robustness to Appearance Changes}
We vary the target appearance and surrounding scene while preserving object geometry and motion. Each appearance perturbation is applied on top of the main-paper camera setting; the two combined conditions test simultaneous visual changes.

\paragraph{Object color.} We apply category-specific RGB tints to the object's diffuse appearance and textured surfaces, retaining the texture's luminance detail. In normalized RGB, the colors are box $(0.12,0.62,0.50)$, door $(0.46,0.64,0.32)$, refrigerator $(0.23,0.43,0.68)$, grill $(0.17,0.35,0.72)$, laptop $(0.78,0.58,0.32)$, microwave $(0.68,0.19,0.28)$, oven $(0.23,0.54,0.32)$, washing machine $(0.28,0.60,0.72)$, and toilet $(0.62,0.49,0.78)$. Opening and closing tasks of the same asset use the same tint. Geometry, articulation, and motion labels are preserved.

\paragraph{Object texture.} We apply wood grain to boxes and doors, brushed metal to refrigerators, microwaves, and ovens, speckled enamel to grills and washing machines, textured polymer to laptops, and satin ceramic to toilets. Texture parameters are mean gain, contrast, and tile size in meters. In the same category order as above, these triplets are $(0.89,0.37,0.20)$, $(0.90,0.34,0.28)$, $(0.89,0.39,0.31)$, $(0.88,0.40,0.24)$, $(0.88,0.40,0.18)$, $(0.89,0.39,0.22)$, $(0.87,0.40,0.28)$, $(0.80,0.46,0.27)$, and $(0.92,0.33,0.24)$. Existing texture coordinates are retained where available; untextured surfaces receive mapped textures. Object geometry and recorded motion remain unchanged.

\paragraph{Light color.} We multiply the diffuse and specular RGB emissions of enabled scene lights by $(1.0,0.72,0.45)$, producing warmer illumination. Light poses, ambient lighting, and object materials retain their reference settings.

\paragraph{Distractor.} A static can with diameter 7.8\,cm, height 10\,cm, and RGB color $(0.24,0.38,0.50)$ is placed on the table. We search a $31\times31$ placement grid, requiring at least 230 visible pixels in each initial camera view and a 2\,cm clearance from the object's swept motion. The placement also keeps the target's full-motion mask union unobstructed.

\paragraph{Table color.} We multiply the existing tabletop texture's RGB channels by $(0.89,0.98,1.25)$ to obtain a light-oak appearance. This retains the original texture pattern and table geometry while changing its color balance.

\paragraph{Table texture.} We apply a light-gray fine-grain texture with a configured mapping scale of 0.45\,m. The table's shape and placement, target object, lighting, and camera remain those of the reference condition.

\paragraph{Background texture.} We apply a light-sand plaster texture to the room walls, with a configured mapping scale of 1.4\,m and wall diffuse RGB $(0.82,0.80,0.76)$. Wall geometry and the foreground manipulation setup remain unchanged.

\paragraph{Combined perturbations.} We evaluate two combinations: object texture with light color and distractors, and table texture with table color and background texture. Each component uses the corresponding single-factor setting above, on top of the main-paper camera condition.

HingeTrace achieves 40.53--44.00\% success across the seven individual appearance and scene changes, outperforming ACT in each condition. Under the object and scene combinations, it reaches 40.80\% and 41.87\%, compared with 25.33\% and 21.60\% for ACT. The largest individual gain is 21.07 percentage points under table-texture changes, indicating that 3D keypoint guidance remains useful when surrounding visual context changes.

\subsection{Generalization Across Object Sizes}
We uniformly scale the articulated asset to $0.90,0.95,1.00,1.05$, or $1.10$ times its reference size. Each scale contains 75 episodes, with five views for each of the 15 tasks. Successful native demonstrations are regenerated for the scaled geometry, and point clouds and keypoint labels are generated consistently. Each scale therefore contains its own manipulation instances, including the nominal-size group. Policy comparisons use the same instances within each group.

Across all scales, HingeTrace matches GT 3D guidance at 35.73\% success, exceeding ACT (28.00\%) and GT 2D guidance (27.47\%). Scaling changes both the keypoint trajectory and contact configuration; the 7.73-percentage-point gain over ACT shows that predicted guidance remains useful under these geometric changes.

\subsection{Task-Level Coverage and Paired Robustness}
\begin{figure*}[!tb]\centering
\includegraphics[width=\textwidth]{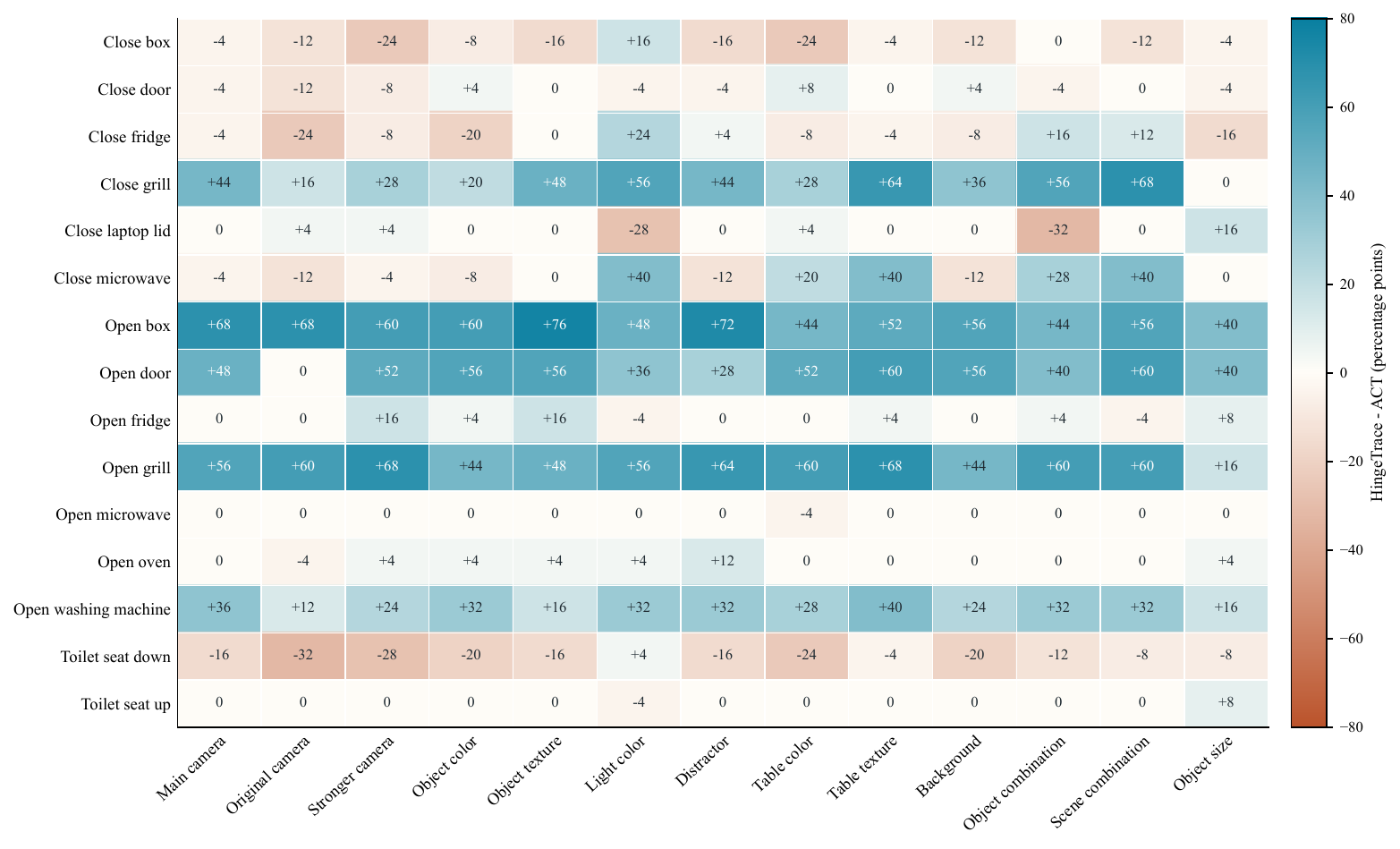}
\caption{Task-wise success-rate gains of HingeTrace over ACT across all 13 conditions. Values are percentage points; blue denotes positive gains and orange denotes negative gains. Each cell compares the same episodes under the two policies.}
\label{fig:task_robustness}
\end{figure*}

Figure~\ref{fig:task_robustness} reports HingeTrace--ACT success-rate differences for all tasks and perturbations. Each task has the same number of episodes, so the aggregate rate equals the task-macro average.

Averaged over all conditions, HingeTrace improves nine of the 15 tasks. The largest gains occur in opening the box (57.23 percentage points), opening the grill (54.15), opening the door (44.92), closing the grill (39.08), and opening the washing machine (27.38). The gain varies with the operation: box closing shows a 9.23-point decrease, in contrast to the large improvement in box opening. The number of improved tasks increases from five in the main-paper camera condition to eight under stronger camera perturbations.

\paragraph{Uncertainty with correlated views.} We use 10,000 task-stratified bootstrap resamples, sampling demonstrations with replacement within each task while retaining their five views and method pairings. The 95\% percentile intervals for the HingeTrace--ACT gain are [10.67,18.40] percentage points under the main-paper camera setting, [7.20,17.07] under stronger camera perturbations, and [2.13,13.60] for object-size changes. The lower interval bound exceeds zero in 12 of 13 conditions; the original-camera interval is [$-1.33$,10.13].

\subsection{Prediction Quality and Closed-Loop Outcomes}
We match each main-paper episode to its epoch-10 keypoint prediction by task, camera, and demonstration. Within each task, the 25 episodes are ranked by 3D ADE and divided into five equal-sized groups. Success rates are averaged equally over tasks to keep the task composition fixed.

\begin{figure*}[!tb]\centering
\includegraphics[width=.96\textwidth]{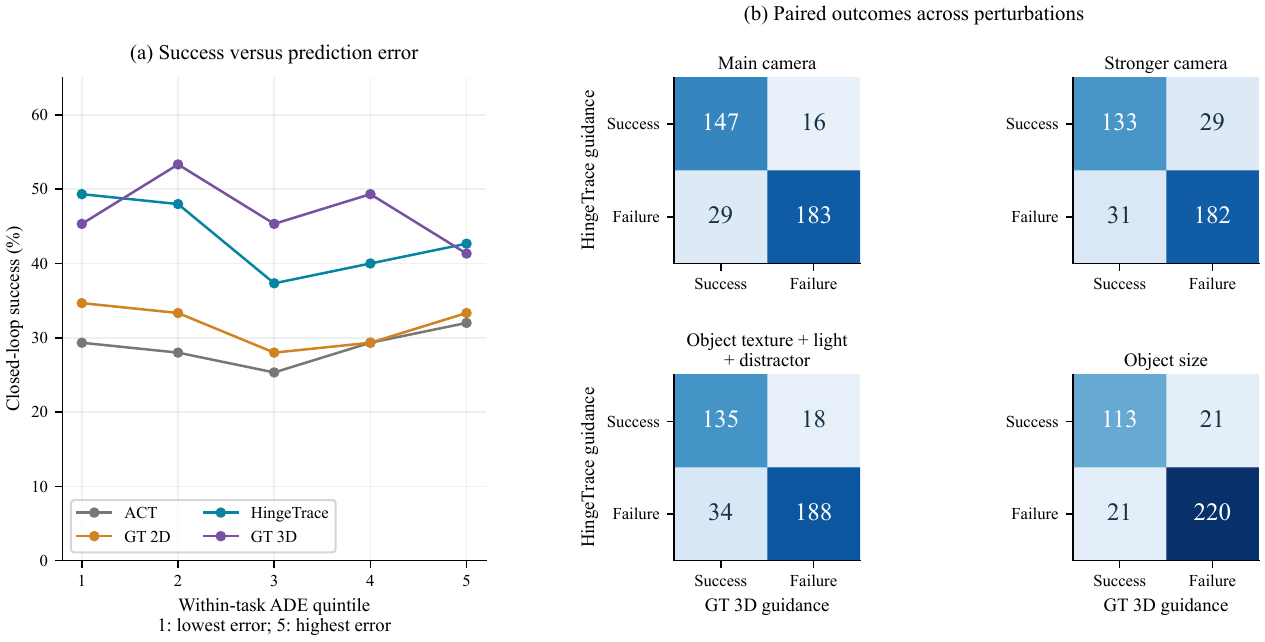}
\caption{Prediction quality and paired execution outcomes. (a) Success rates across five within-task predicted-trajectory ADE groups in the main-paper camera setting. All four policies use the same groups. (b) Paired outcomes of predicted and GT 3D guidance under four perturbation settings. Rows denote predicted-guidance outcomes and columns denote GT-guidance outcomes; entries count episodes. Both guidance sources use the same execution-policy checkpoint.}
\label{fig:prediction_execution}
\end{figure*}

Across the five groups, mean ADE ranges from 1.30 to 2.44\,cm. HingeTrace achieves success rates of 49.33\%, 48.00\%, 37.33\%, 40.00\%, and 42.67\%, exceeding ACT in every group. The two lowest-error groups achieve the highest success rates. The non-monotonic trend in the remaining groups indicates that execution outcomes also depend on the manipulation instance.

In the main-paper condition, predicted and GT 3D guidance share 147 successes and 183 failures. GT guidance alone succeeds in 29 episodes, and predicted guidance alone in 16, accounting for the 13-episode (3.47-percentage-point) aggregate gap. This substantial overlap shows that predicted keypoint trajectories preserve much of the guidance provided by GT trajectories for execution.

Across the additional paired conditions in Fig.~\ref{fig:prediction_execution}(b), stronger camera perturbations yield 133 shared successes, 31 GT-only successes, and 29 predicted-only successes. The combined object-texture, lighting, and distractor condition yields 135 shared successes, 34 GT-only successes, and 18 predicted-only successes. Under object-size changes, each guidance source succeeds on 134 episodes: 113 are shared, and 21 are unique to each source. The paired comparison thus reveals differences in successful episodes that aggregate success rates alone do not capture.

\section{Additional Trajectory Prediction Analysis}
\subsection{Evaluation Protocol}
We analyze the epoch-10 HingeTrace and RGB-to-3D predictors on 900 simulation sequences (Simulation) and 600 real-scene synthetic sequences (Real-scene). Both receive the same initial keypoints; HingeTrace additionally receives a target-object point cloud. Evaluation covers $K=10$ keypoints over $T=15$ future prediction steps, excluding the given initial keypoints $X_0$. Unless stated otherwise, errors are measured in centimeters in the initial camera frame.

\subsection{Distribution of Per-Sequence Errors}
\begin{figure*}[!tb]\centering
\includegraphics[width=\textwidth]{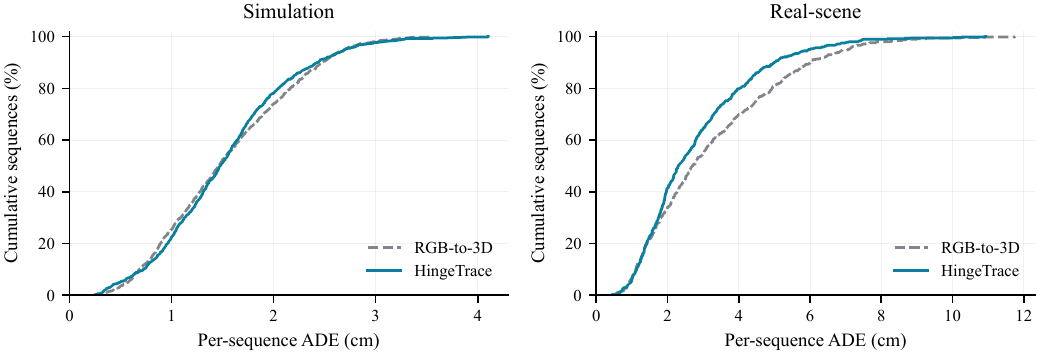}
\caption{Cumulative distributions of per-sequence ADE. Each sequence receives equal weight; curves farther left indicate lower errors.}
\label{fig:error_distribution}
\end{figure*}

Figure~\ref{fig:error_distribution} shows the cumulative distribution of per-sequence ADE over its full range, with equal weight assigned to each sequence. On Real-scene, HingeTrace reduces median ADE from 2.70 to 2.30\,cm, the 90th percentile from 6.00 to 4.99\,cm, and the 95th percentile from 7.05 to 5.95\,cm. ADE is lower on 344 of 600 paired sequences (57.3\%). The reduced median and upper percentiles show improvements in both typical and high-error cases. On Simulation, the distributions nearly overlap, with median ADEs of 1.47/1.48\,cm for RGB-to-3D/HingeTrace. The distributional improvement from point-cloud conditioning is therefore most pronounced on Real-scene.

\subsection{Motion Along the Viewing Direction}
We group sequences by their mean absolute depth displacement from the initial keypoints:
\begin{equation}
d_z=\frac{1}{TK}\sum_{t=1}^{T}\sum_{k=1}^{K}|z_{t,k}-z_{0,k}|.
\end{equation}
Here, $z$ is depth along the initial camera optical axis. Within each split, sequences are ranked by ground-truth $d_z$ and divided into three equal-sized groups. Table~\ref{tab:depth} compares RGB-to-2D with the projected outputs of RGB-to-3D and HingeTrace, using the same pixel targets and initial camera calibration.
\begin{table}[htbp]\centering\small
\setlength{\tabcolsep}{3pt}
\caption{Pixel ADE by depth-motion group. Depth is the range of sequence-level $d_z$ in cm; 2D, 3D, and Ours denote RGB-to-2D, RGB-to-3D, and HingeTrace.}
\label{tab:depth}
\begin{tabular*}{\columnwidth}{@{\extracolsep{\fill}}llrrr@{}}
\toprule
Group & Depth (cm) & 2D & 3D & Ours \\
\midrule
\multicolumn{5}{@{}l}{\textit{Simulation}} \\
Low & 1.04--3.83 & 18.60 & 6.75 & 6.77 \\
Middle & 3.85--6.68 & 19.80 & 6.52 & 6.34 \\
High & 6.72--16.61 & 34.19 & 6.75 & 6.86 \\
\midrule
\multicolumn{5}{@{}l}{\textit{Real-scene}} \\
Low & 1.92--6.59 & 26.00 & 5.84 & 5.32 \\
Middle & 6.66--11.28 & 27.35 & 5.82 & 4.72 \\
High & 11.29--27.08 & 28.96 & 7.09 & 5.64 \\
\bottomrule
\end{tabular*}

\end{table}
On Simulation, RGB-to-2D ADE rises from 18.60 to 34.19 pixels between the low- and high-depth groups, whereas RGB-to-3D remains near 6.75 pixels. This difference is already present under RGB-only input. In the Real-scene high-depth group, HingeTrace further reduces ADE from RGB-to-3D's 7.09 to 5.64 pixels, compared with 28.96 for RGB-to-2D. These comparisons distinguish the benefit of 3D prediction targets from the additional gain provided by geometric input.

\subsection{Autoregressive Error Accumulation}
\begin{figure*}[!tb]\centering
\includegraphics[width=.94\textwidth]{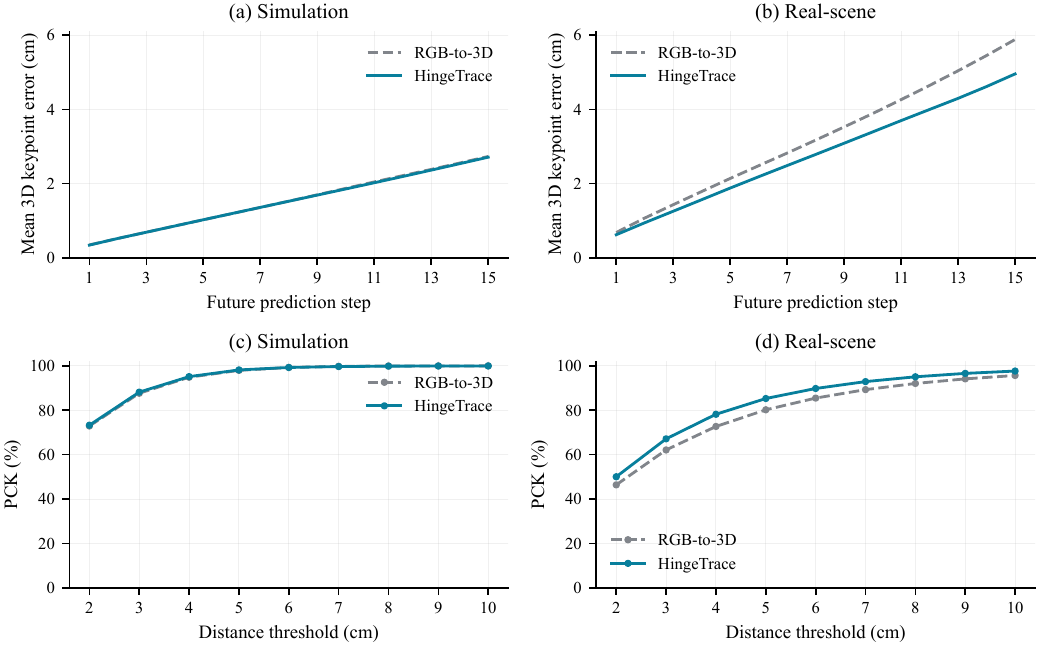}
\caption{HingeTrace and RGB-to-3D prediction accuracy. (a,b) Mean 3D keypoint error at each prediction step. (c,d) PCK over distance thresholds. All metrics exclude the given initial keypoints.}
\label{fig:trajectory_curves}\end{figure*}

HingeTrace predicts the next keypoint configuration from the initial observation and previously predicted keypoints. For $N$ test sequences, we measure mean 3D keypoint error at each prediction step:
\begin{equation}
E_t=\frac{1}{NK}\sum_{n=1}^{N}\sum_{k=1}^{K}\left\|\widehat{x}_{n,t,k}-x_{n,t,k}\right\|_2,\quad t=1,\ldots,T.
\end{equation}
Figure~\ref{fig:trajectory_curves}(a,b) shows that error grows from 0.342 to 2.711\,cm on Simulation and from 0.622 to 4.955\,cm on Real-scene. To examine the contribution of predicted history, Table~\ref{tab:tf} compares autoregressive (AR) evaluation with teacher forcing (TF), which provides the same checkpoint with ground-truth keypoint histories. ADE increases from 0.303 to 1.525\,cm on Simulation and from 0.483 to 2.784\,cm on Real-scene when predicted histories are used. Evaluating complete autoregressive trajectories therefore captures accumulated errors that teacher forcing does not.

\begin{table}[htbp]\centering\small
\setlength{\tabcolsep}{3pt}
\caption{Autoregressive (AR) and teacher-forced (TF) keypoint prediction errors, in cm.}
\label{tab:tf}
\begin{tabular*}{\columnwidth}{@{\extracolsep{\fill}}lrrr@{}}
\toprule
Model & AR ADE & AR FDE & TF ADE \\
\midrule
\multicolumn{4}{@{}l}{\textit{Simulation}} \\
RGB-to-3D & 1.534 & 2.731 & 0.309 \\
HingeTrace & 1.525 & 2.711 & 0.303 \\
\midrule
\multicolumn{4}{@{}l}{\textit{Real-scene}} \\
RGB-to-3D & 3.219 & 5.883 & 0.519 \\
HingeTrace & 2.784 & 4.955 & 0.483 \\
\bottomrule
\end{tabular*}

\end{table}

On Simulation, the two predictors have similar step-wise errors. On Real-scene, HingeTrace has lower error at every step, with the gap increasing from 0.061 to 0.928\,cm. Its AR ADE improvement over RGB-to-3D is 0.435\,cm, compared with 0.036\,cm under teacher forcing. The larger gain under autoregressive evaluation suggests that point-cloud geometry helps maintain prediction accuracy as the model relies on its own keypoint history.

Figure~\ref{fig:trajectory_curves}(c,d) complements these averages with keypoint accuracy over 2--10\,cm tolerances. On Real-scene, HingeTrace improves PCK from 46.39\% to 50.03\% at 2\,cm and from 80.21\% to 85.30\% at 5\,cm, with gains across the full threshold range.

\subsection{Robustness to Estimated Point Clouds}
\label{sec:estimated_geometry}

Table~\ref{tab:estimated_geometry} separates the effects of point-cloud estimation and initial-keypoint recovery. We pair each point-cloud source---original or MoGe-2~\cite{wang2026moge}---with either GT or surface-recovered initial keypoints. All four conditions share the epoch-10 checkpoint, test sequences, RGB images, instructions, and trajectory targets. The original-cloud/GT-keypoint row reports the main-paper HingeTrace results. For estimated clouds, we back-project MoGe-2 depth from the initial RGB image using the recorded camera intrinsics and retain the target using its saved mask. Both cloud sources use the same point-cloud preprocessing.

\paragraph{Recovering initial keypoints.} We project GT 3D keypoints into the image to simulate accurate 2D annotations, then intersect their rays with a part surface fitted to exact rendered depth. For Simulation, depth is rendered in CoppeliaSim; for Real-scene, it is rendered from the synthetic asset meshes. Both use the recorded geometry, articulation, placement, and camera parameters. The two recovered-keypoint conditions share identical keypoints. MoGe-2 provides only the input cloud, not the depth used for keypoint recovery.

\begin{table}[htbp]
 \centering\small
 \caption{\textbf{Point-cloud and initial-keypoint robustness.} Original + GT denotes \method{}. Fitted keypoints are recovered from 2D annotations and surfaces fitted to exact rendered depth, and are shared across cloud conditions. ADE/FDE are in cm ($\downarrow$); PCK is in \% ($\uparrow$).}
 \label{tab:estimated_geometry}
 \setlength{\tabcolsep}{2pt}\renewcommand{\arraystretch}{1.10}
 \begin{tabular*}{\columnwidth}{@{\extracolsep{\fill}}llcccc@{}}
 \toprule
 & & & & \multicolumn{2}{c}{PCK (\%)} \\
 \cmidrule(l){5-6}
 Cloud & \shortstack{Initial\\keypoints} & \shortstack{ADE\\(cm)} & \shortstack{FDE\\(cm)} & 3 cm & 5 cm \\
 \midrule
 \multicolumn{6}{@{}l}{\textit{Simulation}} \\
 Original & GT & 1.525 & 2.711 & 88.17 & 98.18 \\
 Original & Fitted & 1.981 & 3.124 & 82.13 & 96.34 \\
 MoGe-2 & Fitted & 1.984 & 3.122 & 82.21 & 96.21 \\
 MoGe-2 & GT & 1.534 & 2.732 & 88.06 & 98.02 \\
 \midrule
 \multicolumn{6}{@{}l}{\textit{Real-scene}} \\
 Original & GT & 2.784 & 4.955 & 67.12 & 85.30 \\
 Original & Fitted & 6.592 & 9.202 & 46.78 & 64.35 \\
 MoGe-2 & Fitted & 6.587 & 9.205 & 46.62 & 64.50 \\
 MoGe-2 & GT & 2.773 & 4.930 & 67.46 & 85.35 \\
 \bottomrule
 \end{tabular*}
\end{table}

\paragraph{Point-cloud estimation.} With GT keypoints fixed, replacing the original cloud with MoGe-2 changes ADE from 1.525 to 1.534\,cm on Simulation and from 2.784 to 2.773\,cm on Real-scene. With recovered keypoints, ADE differs by less than 0.006\,cm between cloud sources. Across all paired comparisons, PCK@5\,cm changes by at most 0.16 percentage points, showing that estimated clouds retain the geometry needed for prediction.

\paragraph{Initial-keypoint recovery.} With the original cloud fixed, recovered keypoints raise ADE from 1.525 to 1.981\,cm on Simulation and from 2.784 to 6.592\,cm on Real-scene. MoGe-2 clouds yield nearly identical results. Mean initial-keypoint errors are 0.79 and 3.81\,cm, respectively, indicating greater sensitivity to keypoint localization than to the cloud source.

\begin{figure*}[!tb]
\centering
\includegraphics[width=\textwidth]{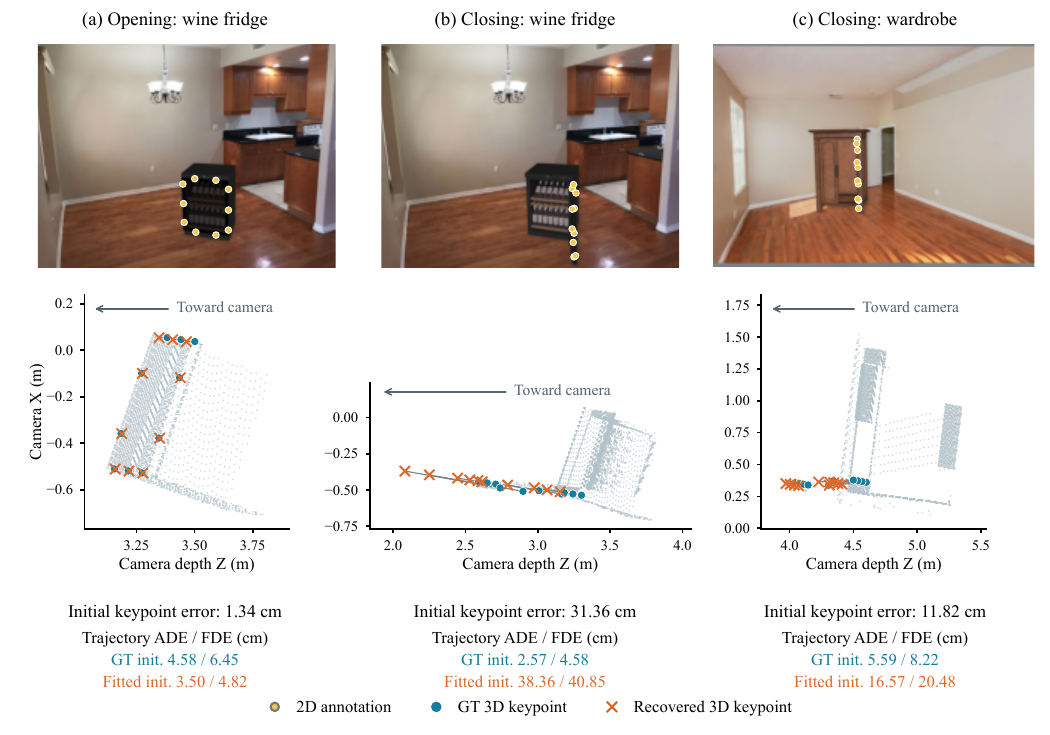}
\caption{\textbf{Initial-keypoint recovery and its effect on prediction.} Top: original Real-scene RGB observations with projected 2D annotations. Bottom: the same camera-frame top view (X--Z plane) for all cases, with equal metric scaling on both axes. Camera depth Z increases to the right. Thin segments pair GT and recovered positions of each keypoint. Initial-keypoint errors and trajectory ADE/FDE are in cm; trajectory comparisons keep the original cloud fixed. Panels (a,b) show paired opening and closing examples of the same asset and scene; (c) shows another closing example.}
\label{fig:estimated_keypoint_cases}
\end{figure*}

\paragraph{Closing tasks account for most of the increase.} With the original cloud fixed on Real-scene, replacing GT with recovered keypoints changes opening ADE/FDE from 2.89/5.19 to 3.14/5.32\,cm, but closing errors from 2.67/4.72 to 10.04/13.08\,cm. Mean initial-keypoint recovery errors are 0.77\,cm for opening and 6.85\,cm for closing, linking the larger trajectory errors to the initial geometry of closing examples.

\paragraph{Grazing views amplify depth errors.} Closing examples start with the part open at 85--105 degrees. At grazing viewpoints, annotation rays are nearly parallel to the fitted surface, so small surface offsets cause large intersection errors. In Fig.~\ref{fig:estimated_keypoint_cases}(a,b), the paired wine-fridge examples have similar mean GT-keypoint-to-plane distances (1.16/1.19\,cm), but ray-to-surface angles of 61.8/2.0 degrees. Recovery error rises from 1.34 to 31.36\,cm; the closing example has 29.90\,cm mean absolute Z error, directed toward the camera along the annotation rays. The wardrobe example shows the same depth discrepancy. At grazing views, accurate surface fitting is therefore essential for recovering keypoints even from exact rendered depth.

\paragraph{Propagation to trajectory prediction.} Biased initial keypoints provide an incorrect starting configuration. Replacing only these keypoints raises ADE/FDE from 2.57/4.58 to 38.36/40.85\,cm in the wine-fridge closing example and from 5.59/8.22 to 16.57/20.48\,cm in the wardrobe example. Across Real-scene, initial recovery error correlates with ADE and FDE (Pearson $r=0.94$ and $0.89$). Combined with the negligible effect of changing the cloud source, these results identify initial-keypoint localization as the dominant source of error in these recovery experiments.

\end{document}